\documentclass[Afour,sageh,times,twocolumn]{sagej}
\usepackage[dvipsnames]{xcolor}
\usepackage{graphicx}
\usepackage{bm}
\usepackage{array}
\usepackage{tikz}
\usepackage{ulem}
\usetikzlibrary{arrows.meta,positioning}
\usepackage[colorlinks,bookmarksopen,bookmarksnumbered,citecolor=blue,urlcolor=blue,linkcolor=blue]{hyperref}
\IfFileExists{orcidlink.sty}{\usepackage{orcidlink}}{\newcommand{\orcidlink}[1]{}}
\newcommand{\orcid}[1]{\,\orcidlink{#1}}
\usepackage{booktabs,tabularx,makecell,threeparttable,siunitx}
\usepackage{verbatim}
\usepackage{multirow,stackengine}

\renewcommand{\arraystretch}{1.3}

\usepackage{subcaption}
\usepackage[export]{adjustbox}

\title{SPECTRA: A Stereo Event Camera Driving Dataset for Multimodal Perception}
\runninghead{Dachraoui et al.}

\author{Jihed Dachraoui\affilnum{1,*}\orcid{0009-0005-9931-9963}, Anass El Moudni\affilnum{1,*}\orcid{0009-0001-0140-3317}, Elsa Planterose\affilnum{2}\orcid{0009-0009-0861-4326}, Sebastien Kramm\affilnum{1}\orcid{0000-0002-2317-0155}, Hind~Laghmara\affilnum{2}\orcid{0000-0002-5085-1159}, Fabio Morbidi\affilnum{3}\orcid{0000-0002-7187-3410} and R\'emi Boutteau\affilnum{1}\orcid{0000-0003-1078-5043}}

\affiliation{\affilnum{1}Universit\'e Rouen Normandie, INSA Rouen Normandie, Universit\'e Le Havre Normandie, Normandie Universit\'e, LITIS UR 4108, Rouen, France, \{anass.el-moudni, jihed.dachraoui, sebastien.kramm, remi.boutteau\}@univ-rouen.fr\\
\affilnum{2}INSA Rouen Normandie, Universit\'e Rouen Normandie, Universit\'e Le Havre Normandie, Normandie Universit\'e, LITIS UR 4108, Rouen, France, \{elsa.planterose, hind.laghmara\}@insa-rouen.fr\\
\affilnum{3}Sorbonne Universit\'e, ISIR UMR 7222, Paris, France, fabio.morbidi@sorbonne-universite.fr\\
\affilnum{*}These authors contributed equally to this work.}

\corrauth{Jihed Dachraoui, LITIS UR 4108, Universit\'e Rouen Normandie, Rouen, France.}

\email{jihed.dachraoui@univ-rouen.fr}

\makeatletter
\def\@maketitle{%
\vspace*{-34pt}\null
\begin{center}\begin{sf}
\begin{minipage}[t]{\textwidth}
  \vskip 12.5pt
  {\raggedright\titlesize\textbf{\@title}\par}
  \vskip 1.5em
\end{minipage}
{\par\large\lineskip .5em{\raggedright\textbf{\@author}\par}}
\vskip 40pt
{\noindent\usebox\absbox\par}
{\vspace{20pt}{\noindent\normalsize\@keywords}\par}
\end{sf}\end{center}
\vspace{22pt}\par}
\def\ps@title{%
\def\@oddhead{\parbox{\textwidth}{\mbox{}\\[-1pt]\noindent\rule{\textwidth}{0.5pt}}}%
\let\@evenhead\@oddhead
\def\@oddfoot{}\let\@evenfoot\@oddfoot}
\def\ps@sagepage{%
\let\@mkboth\@gobbletwo
\def\@evenhead{\parbox{\textwidth}{\normalsize\sagesf\thepage\hfill\itshape SPECTRA\\[-6pt]\noindent\rule{\textwidth}{0.25pt}}}%
\def\@oddhead{\parbox{\textwidth}{\normalsize\sagesf{\itshape{\leftmark}}\hfill\thepage\\[-6pt]\noindent\rule{\textwidth}{0.25pt}}}%
\def\@evenfoot{}\def\@oddfoot{}}
\makeatother

\begin{document}

\begin{abstract}
Event cameras offer a high temporal resolution and a high dynamic range, but driving datasets with stereo events and dense depth labels remain scarce. We present SPECTRA, a stereo event camera driving dataset recorded with two $1280\times720$ event cameras, a stereo RGB pair, a 32-beam LiDAR and an RTK-aided GNSS/INS. A GPS-aligned 20\,Hz trigger exposes the RGB cameras and is recorded by the event streams. The release contains 26 curated sequences (24.8\,min, 10.2\,km) recorded by day, at dawn, at night and in tunnels, with 29,553 stereo RGB pairs, 25.7 billion events and 27,648 depth frames, provided wherever the LiDAR map is confirmed by the live scan. Each depth frame comes with the measured LiDAR points as sparse ground truth, a dense depth map filled from them, a per-pixel support map, a moving-object layer and the stereo disparity. Each sequence has its own calibration and a trajectory anchored to the GNSS/INS. We validate the dataset with established methods for three tasks: RGB depth estimation, LiDAR odometry, and stereo event-based depth estimation. Fine-tuning a stereo event network on SPECTRA reduces its disparity error by 33\,\%, which shows that the labels are suitable for training as well as evaluation.
\end{abstract}


\maketitle

\begin{figure*}[t]
  \centering
  \includegraphics[width=\textwidth]{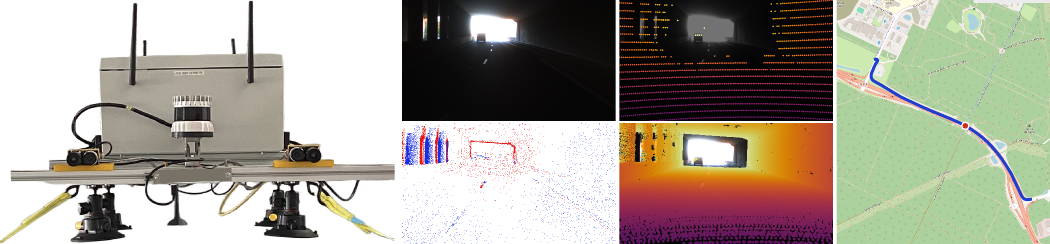}
  \caption{Sensor suite and dataset overview on one frame at a tunnel exit, where the RGB image saturates while the events still show the scene. Left: the roof-mounted rig. Middle: rectified left RGB image (top) and 40\,ms window of left events ending at the trigger edge of the image (bottom, red: positive, blue: negative polarity). Right: live LiDAR scan nearest the image, projected into the rectified left image (top), and released dense depth over the rectified left image (bottom). Both use the inferno color map on a log scale from 2\,m (dark purple) to 50\,m (yellow), and the image is visible where there is no depth, e.g., beyond 50\,m. Far right: GNSS/INS track of the sequence with the vehicle position (map data \copyright\ OpenStreetMap contributors).}
  \label{fig:eyecatcher}
\end{figure*}

\section{Introduction}

Robust perception is central to robotics and intelligent vehicles~\citep{LiMoIb_TITS23}. Frame-based cameras remain the default sensor, yet they struggle with fast motion and difficult lighting, and this has driven interest in other sensing modalities. Event cameras are one of them. Each pixel reports brightness changes asynchronously, and the resulting high temporal resolution, low latency and high dynamic range suit precisely the situations in which frames fail.

With two event cameras, depth and 3D scene structure can be estimated as well, which matters for obstacle detection, navigation and localization. Progress on stereo event perception is held back by data, however: few driving datasets offer stereo events together with dense depth and moving objects. DSEC~\citep{Gehrig2021}, M3ED~\citep{Chaney_2023_CVPR} and CoSEC~\citep{peng2024cosec} provide stereo or high-resolution events with LiDAR depth. None of them, however, combines dense depth labels that include moving objects, a geo-referenced trajectory that stays anchored through GNSS outages, and an exposure trigger recorded in the event streams (Table~\ref{tab:comparison}).

We built SPECTRA, a stereo event dataset for autonomous driving, to fill this gap. It covers day, dawn, night and tunnels under varied motion (Fig.~\ref{fig:eyecatcher}), and records stereo event cameras, stereo high-resolution RGB cameras, a LiDAR and a GNSS/INS with RTK corrections.

Our contributions are:
\begin{itemize}
    \item A synchronized recording with stereo $1280\times720$ event cameras, a stereo RGB pair, a LiDAR and an RTK-aided GNSS/INS, in which a GPS-aligned 20\,Hz trigger is recorded in the event streams. All sensors are calibrated, and each sequence comes with its calibration parameters.
    \item A geo-referenced trajectory: LiDAR--inertial odometry anchored to a high-grade GNSS/INS, which stays consistent through tunnels.
    \item Dense depth maps up to 50\,m on 27,648 frames, including moving objects, released with the measured LiDAR points, a per-pixel support map, a moving-object layer and the corresponding stereo disparity.
    \item Recordings at dawn, at night, in tunnels and in stop-and-go urban traffic, with baselines for monocular depth, LiDAR odometry and stereo event depth. Fine-tuning a stereo event network on SPECTRA reduces its disparity error by 33\,\% on test sequences not used for training.
\end{itemize}

A preliminary version of this work was presented at the IROS 2025 NeuRobots workshop~\citep{dachraoui2025spectra}. It released no data and gave no quantitative evaluation. This article presents the public release, new depth labels, quality checks and baselines.

The rest of the paper is organized as follows. After a review of event-based and multimodal driving datasets (Section~\ref{sota}), Section~\ref{dataset} describes the hardware, the calibration and the recorded sequences. Section~\ref{sec:depth_gt} explains how the trajectory and the depth labels are produced, including the handling of moving objects and the segmentation-guided fill. The checks applied to the release are reported in Section~\ref{sec:qa}, and Section~\ref{sec:eval_metric} evaluates existing methods on the data and fine-tunes a stereo event network on it. The paper closes with a discussion of the design choices and limitations, followed by conclusions and future work.
\section{Related work} \label{sota}
\begin{table*}[t]
\centering
\caption{Comparison with real-world event camera datasets that include driving. Ev.: event cameras (resolution, stereo baseline). Frames: frame cameras. Depth: depth ground truth provided per frame. Mov.: per-pixel moving-object layer. Calib.: how often the calibration is provided. Duration and size are for the whole dataset. n.s.: not stated in the source. $\sim$: derived from the per-sequence tables of the source. $^\dagger$: third-party statement on the official website.}
\label{tab:comparison}
\scriptsize
\setlength{\tabcolsep}{2.5pt}
\renewcommand{\arraystretch}{1.15}
\begin{tabular}{@{}>{\raggedright\arraybackslash}p{1.85cm} >{\raggedright\arraybackslash}p{1.3cm} >{\raggedright\arraybackslash}p{1.85cm} >{\raggedright\arraybackslash}p{1.9cm} >{\raggedright\arraybackslash}p{1.2cm} >{\raggedright\arraybackslash}p{1.05cm} >{\raggedright\arraybackslash}p{1.3cm} c >{\raggedright\arraybackslash}p{1.3cm} >{\raggedright\arraybackslash}p{1.0cm} l@{}}
\toprule
\textbf{Dataset} & \textbf{Platform} & \textbf{Ev.} & \textbf{Frames} & \textbf{LiDAR} & \textbf{GNSS/INS} & \textbf{Depth} & \textbf{Mov.} & \textbf{Calib.} & \textbf{Duration} & \textbf{Size} \\
\midrule
DDD20~\citep{hu2020ddd20} & car & 1$\times$346$\times$260 & APS (gray) & -- & vehicle GPS & -- & -- & n.s. & 51\,h & 1.3\,TB  \\
MVSEC~\citep{zhu2018multivehicle} & car, drone, hand., moto. & 2$\times$346$\times$260, 10\,cm & 2$\times$gray stereo & VLP-16 & GPS (2\,m) & accum. LiDAR & -- & per day & $\sim$68\,min & $\sim$186\,GB  \\
DSEC~\citep{Gehrig2021} & car & 2$\times$640$\times$480, 60\,cm & 2$\times$1440$\times$1080 color, 51\,cm & VLP-16 & RTK GNSS & disparity (accum.) & -- & per sequence & 53\,min & $\sim$453\,GB  \\
ViViD++~\citep{lee2022vivid++} & car, hand. & 1$\times$640$\times$480 & RGB + thermal & OS1-64 & RTK GNSS & -- & -- & per platform & $\sim$4.5\,h & n.s.  \\
M3ED~\citep{Chaney_2023_CVPR} & car, legged, aerial & 2$\times$1280$\times$720$^\dagger$ & gray stereo + RGB & OS1-64 & n.s. & yes & -- & per session & 110\,min driving$^\dagger$ & n.s.  \\
ECMD~\citep{chen2023ecmd} & car & 2$\times$346$\times$260 + 2$\times$640$\times$480, 30\,cm & 2$\times$1920$\times$1200 color, 30\,cm + thermal & HDL-32E + 2$\times$16-ch. & RTK GNSS/INS & -- & -- & n.s. & 201\,min & n.s.  \\
Fusion\-PortableV2~\citep{wei2024fusionportablev2} & car, legged, UGV, hand. & 2$\times$346$\times$260 & 2$\times$1024$\times$768 color & OS1-128 & RTK GNSS/INS & LiDAR proj. & -- & by date & 2.5\,h & n.s.  \\
CoSEC~\citep{peng2024cosec} & car & 2$\times$1280$\times$720, coaxial with frames & 2$\times$2048$\times$1536 color & VLP-32C & RTK GNSS/INS & LiDAR proj. (filtered) & -- & n.s. & 61\,min & n.s.  \\
\midrule
\textbf{SPECTRA} (ours) & car & 2$\times$1280$\times$720, 40\,cm & 2$\times$1280$\times$720 color, 46\,cm & OS1-32 & RTK GNSS/INS & dense GT, sparse, disparity & \checkmark & per sequence & 24.8\,min & 367.3\,GB  \\
\bottomrule
\end{tabular}
\end{table*}

\subsection{Why do datasets matter?}
Shared datasets are what makes methods for depth estimation, pose estimation and SLAM comparable: they fix the data on which methods are trained, validated and compared. KITTI~\citep{Geiger2013IJRR, Fritsch2013ITSC, Menze2015CVPR}, with synchronized RGB cameras, a LiDAR, a GNSS/INS and public leaderboards, has shaped driving research for more than a decade. Stereo event depth has no such reference yet, because driving datasets with stereo events, dense depth and moving objects are scarce.

\subsection{Synthetic event datasets}
Synthetic event data avoids the cost of recording and annotating large datasets. ESIM~\citep{rebecq2018esim} renders events from known trajectories and scenes with the contrast-threshold model and is widely used for pretraining and ablation studies. Video-to-Events~\citep{gehrig2020video} and v2e~\citep{hu2021v2e} convert ordinary video into events, so that conventional video datasets can be reused for pretraining. For driving, CARLA~\citep{dosovitskiy2017carla} and its DVS plug-ins have produced labeled datasets such as EventScape~\citep{RAL21Gehrig}, SEVD~\citep{aliminati2024sevd} and SLED~\citep{BrebionMoDa_SCIA23, brebion2025delta}.
Simulation offers a virtually unlimited amount of data and full control over the conditions, such as illumination or the speed and acceleration of the vehicle. Simulators do not, however, reproduce subtler effects such as sensor-specific noise, varying contrast thresholds or temporal jitter, and a sim-to-real gap remains~\citep{ros2016synthia, man2022review}. Real recordings are therefore still needed to evaluate event-based algorithms reliably.

\subsection{Real-world event datasets}
The first event-based driving datasets, DDD17 and DDD20~\citep{binas2017ddd17,hu2020ddd20}, targeted driver assistance and steering-angle prediction. MVSEC~\citep{zhu2018multivehicle} was one of the first multi-sensor driving benchmarks, with synchronized events, frames, LiDAR and IMU, and with optical flow and SLAM trajectories computed offline by sensor fusion.
DSEC~\citep{Gehrig2021} raised both the resolution and the diversity of scenarios (day and night), improved the flow annotations, and led to task-specific extensions: DSEC-Detection~\citep{gehrig2024low}, DSEC Semantics~\citep{Sun22eccv}, DSEC-MOD~\citep{zhou2023rgbevent} and DSEC-MOS~\citep{zhou2024eventfree} for moving objects, and more recently DSEC-Snow~\citep{muglikar2025event}. Other datasets broaden the sensor set or the application. VECtor~\citep{Gao2022} targets SLAM, ECMD~\citep{chen2023ecmd} adds infrared imagery to stereo events, and ViViD++~\citep{lee2022vivid++} synchronizes events, RGB, thermal, LiDAR and IMU data. M3ED~\citep{Chaney_2023_CVPR} records ground, aerial and legged robots with LiDAR depth, semantics and optical flow, and CoSEC~\citep{peng2024cosec} uses a beam splitter to obtain pixel-aligned event and RGB streams. A recent review~\citep{moniri2026event} lists the publicly available event datasets by camera motion, sensor resolution and main use case. Here we focus on driving.

DSEC is the reference benchmark for stereo event depth, yet its event cameras have VGA resolution, its disparity comes from accumulated LiDAR from which moving objects are removed, and it has no ground-truth trajectory~\citep{ghosh2025survey}. M3ED and CoSEC offer high-resolution events with LiDAR depth and poses, M3ED from several robotic platforms and CoSEC from a coaxial event and frame rig, but neither has a moving-object layer. SPECTRA complements them. It pairs high-resolution stereo events with a separate high-resolution stereo RGB pair. Its dense depth keeps moving objects and comes with the measured points, a support map and the disparity. Its trajectory is anchored to a high-grade GNSS/INS, so that it does not drift in tunnels as LiDAR odometry alone does.

\subsection{Limitations of existing datasets}
Several limitations recur when these datasets are used for depth.
Depth is usually obtained by projecting LiDAR onto the image, so the maps are sparse or semi-dense. This limits supervised training of deep networks and makes a fine-grained error analysis difficult. Even with a careful calibration, drift, timestamp jitter and per-sensor time offsets cause small alignment errors that accumulate over time, which matters most for mapping and SLAM and in fast driving. Night, adverse weather, lens artifacts and high-speed maneuvers are underrepresented or unevenly spread across sequences, which makes robustness comparisons difficult. Finally, splits and metrics for stereo event depth are less standardized than for monocular depth, so methods and datasets are rarely compared like for like.

\subsection{Advantages of SPECTRA}
SPECTRA was designed around three principles to address these gaps (Table~\ref{tab:comparison}). First, a GPS-aligned 20\,Hz hardware trigger is recorded by the event cameras, and each sequence comes with its own calibration file. Second, besides the projected LiDAR points, it provides depth maps densified from the measured points of each segmented region (Section~\ref{sec:densify}). A per-pixel support map and a moving-object layer let users choose how much of the fill to trust for training and for evaluation. Third, the recordings span diverse conditions (day, dawn, night, tunnels), speeds from low to high, and motion patterns from straight roads to roundabouts, including stops that isolate moving objects. This range supports benchmarks for depth estimation, visual SLAM and odometry, and motion segmentation.
\section{Dataset} \label{dataset}
\subsection{Hardware setup}
The sensor suite is summarized in Table~\ref{table_sensors}. Two Prophesee EVK4 event cameras, each with a 1/2.5" IMX636 sensor of 1280$\times$720 pixels, are mounted 40~cm apart. Two FLIR Blackfly S color cameras (BFS-PGE-13Y3C-C) use a 1280$\times$720 region of interest of their 1/2" global-shutter sensors (no binning), with a baseline of 46~cm. They are triggered externally at 20~Hz (rising edge, frame start) and run with continuous auto-exposure, fixed gain, continuous white balance and BayerRG8 output. An Ouster OS1-32 LiDAR with 32 vertical channels, 1024 horizontal points and a 100~m range also runs at 20~Hz. Positioning comes from an iXblue Atlans A7 INS, which combines a Septentrio AsteRx4 GNSS receiver with a 6-DoF IMU, updates at 200~Hz and uses NTRIP RTK corrections, for a horizontal accuracy of 0.6~cm + 0.5~ppm (Table~\ref{table_sensors}). All sensors sit on one roof bar and face forward. From left to right, the cameras are RGB left, event left, event right and RGB right. An Arduino Due synchronizes the sensors, and a NUC 11TNKv7 records and stores the data.
\begin{table}[h!]
\caption{Sensor suite and key specifications. Abbreviations: INS (Inertial Navigation System), GNSS (Global Navigation Satellite System), RTK (Real-Time Kinematic), (H) horizontal, (V) vertical.}
\label{table_sensors}
\begin{center}
\small %
\begin{tabular}{|p{0.34\columnwidth}||p{0.56\columnwidth}|}
\hline
\textbf{Sensor Type} & \textbf{Description} \\
\hline
$2\times$ Prophesee EVK4 & 1/2.5" IMX636 sensor \\
& Resolution: $1280\times720$ pixels \\
&  Baseline: 40\,cm  \\
& Trigger input (special events), 20\,Hz \\
& Shared clock (master/slave cable) \\
\hline
$2\times$ FLIR Blackfly S GigE & 1/2" BFS-PGE-13Y3C-C color sensor with global shutter \\
& Resolution: $1280\times720$ (ROI, no binning) \\
& Hardware trigger, 20\,Hz \\
& Baseline: 46\,cm  \\
\hline
Ouster OS1-32 & 32 vertical channels \\
& 1024 horizontal points \\
&  Range: 100\,m  \\
&  Frequency: 20\,Hz \\
\hline
iXblue Atlans A7 & INS/GNSS \\
& Septentrio AsteRx4 GNSS \mbox{Receiver} \\
& 6-DoF IMU \\
& 200\,Hz update \\
& NTRIP RTK corrections \\
& Accuracy: $0.006\,\mathrm{m} + 0.5\,\mathrm{ppm}^{*}$ (H), $0.010\,\mathrm{m} + 1\,\mathrm{ppm}^{*}$ (V) \\
\hline
\end{tabular}
\end{center}
\smallskip

\noindent
\small Accuracy: manufacturer specification with a fixed RTK solution. $^{*}$1~ppm corresponds to 1~cm per 10~km distance from the GNSS base station.
\end{table}

\subsection{Sensor synchronization}
We wrote a node of the Robot Operating System (ROS) for each event camera to keep the master and slave cameras synchronized, and a custom ROS publisher to visualize the event streams live in~RViz.

Background noise in the event streams could have been reduced by tuning the camera biases for each recording. We kept a single setting instead, so that all sequences remain comparable: both event cameras use the same bias file in every sequence, with \texttt{bias\_diff}~0, \texttt{bias\_diff\_on}~19, \texttt{bias\_diff\_off}~18, \texttt{bias\_fo}~0, \texttt{bias\_hpf}~56 and \texttt{bias\_refr}~184 (offsets from the IMX636 default values).
The sensors receive hardware triggers from the Arduino Due and from the GNSS receiver of the INS.
At the start of each second, the GNSS receiver of the INS emits a pulse-per-second (PPS) signal. The Arduino resets its internal clock on this pulse and restarts its 20~Hz square wave in phase with it.
This wave goes to the two RGB cameras, where each pulse starts an exposure, and to the left event camera.
The two event cameras are joined by a synchronization cable: the left camera (master) provides its clock to the right camera (slave), so that both event streams share the same time base.
The master camera timestamps each rising and falling edge of the 20~Hz signal with its microsecond clock and inserts it into its event stream as an external trigger event (a ``special event''). The Arduino also forwards the GPS NMEA time messages and the PPS signal of the receiver to the LiDAR.

The trigger edges are released in \texttt{trigger.txt}, in the clock of the event cameras, with two edges per RGB exposure.

\subsection{Sensor calibration}
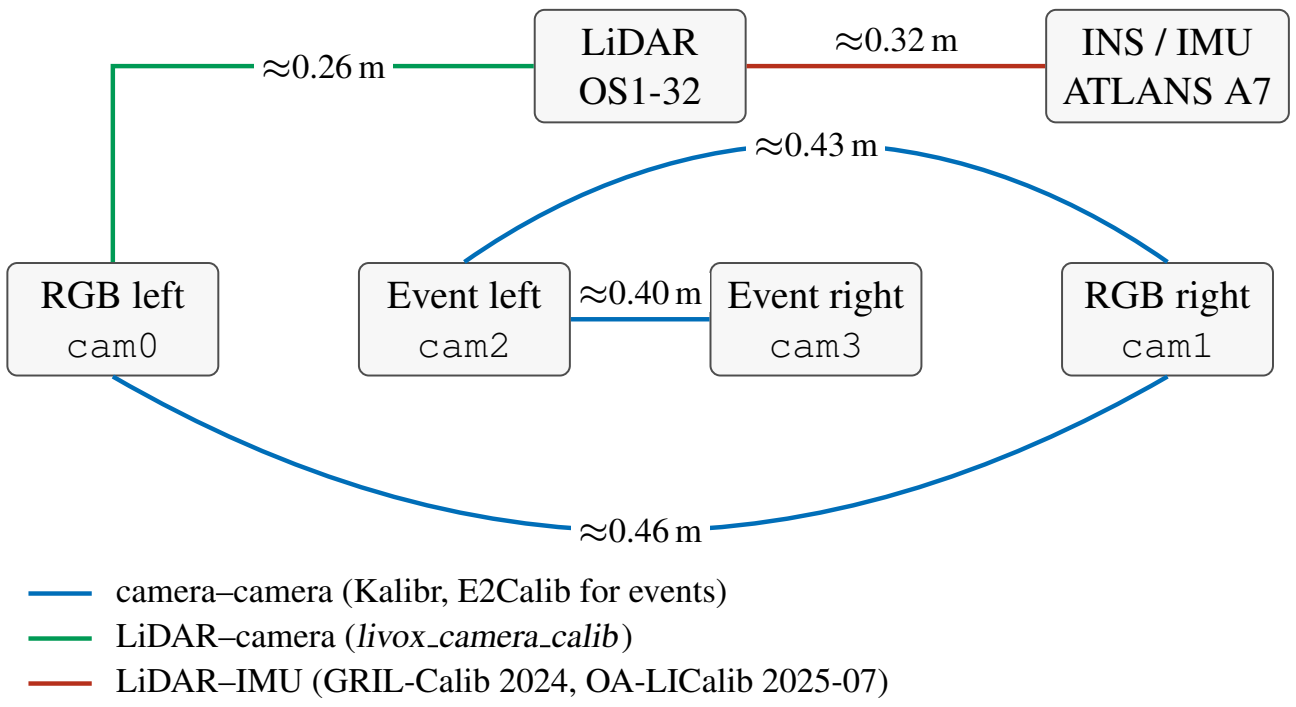
\begin{figure}[t!]
\centering
\resizebox{\columnwidth}{!}{%
\begin{tikzpicture}[
  font=\footnotesize,
  sensor/.style={draw=black!70, rounded corners=2pt, minimum width=1.5cm, minimum height=0.8cm, align=center, fill=black!3},
  kal/.style={draw=NavyBlue, line width=0.9pt},
  lc/.style={draw=ForestGreen, line width=0.9pt},
  li/.style={draw=BrickRed, line width=0.9pt},
  lab/.style={font=\scriptsize, fill=white, inner sep=1.5pt}]
  \node[sensor] (c0) at (0,0)    {RGB left\\\texttt{cam0}};
  \node[sensor] (c2) at (2.5,0)  {Event left\\\texttt{cam2}};
  \node[sensor] (c3) at (5.0,0)  {Event right\\\texttt{cam3}};
  \node[sensor] (c1) at (7.5,0)  {RGB right\\\texttt{cam1}};
  \node[sensor] (L)  at (3.75,1.8) {LiDAR\\OS1-32};
  \node[sensor] (I)  at (7.5,1.8)  {INS / IMU\\ATLANS A7};
  \draw[kal] (c2.east) -- node[lab, above=1pt] {$\approx$0.40\,m} (c3.west);
  \draw[kal] (c2.north) to[out=35,in=145] node[lab, pos=0.5] {$\approx$0.43\,m} (c1.north);
  \draw[kal] (c0.south) to[out=-30,in=-150] node[lab, pos=0.5] {$\approx$0.46\,m} (c1.south);
  \draw[lc] (c0.north) |- node[lab, pos=0.75] {$\approx$0.26\,m} (L.west);
  \draw[li] (L) -- node[lab, above=1pt] {$\approx$0.32\,m} (I);
  \begin{scope}[shift={(-0.6,-1.95)}]
    \draw[kal] (0,0) -- (0.45,0); \node[anchor=west, font=\scriptsize] at (0.5,0) {camera--camera (Kalibr, E2Calib for events)};
    \draw[lc] (0,-0.32) -- (0.45,-0.32); \node[anchor=west, font=\scriptsize] at (0.5,-0.32) {LiDAR--camera (\textsl{livox\_camera\_calib})};
    \draw[li] (0,-0.64) -- (0.45,-0.64); \node[anchor=west, font=\scriptsize] at (0.5,-0.64) {LiDAR--IMU (GRIL-Calib 2024, OA-LICalib 2025-07)};
  \end{scope}
\end{tikzpicture}}
\caption{Calibration graph of the sensor suite, with the cameras in their physical order on the bar. Nodes denote sensors and edges denote estimated extrinsics. Kalibr estimates the four cameras jointly along the chain \texttt{cam0}--\texttt{cam1}--\texttt{cam2}--\texttt{cam3}. Edge labels give the approximate distance between the sensors. The exact extrinsics of each sequence are given in its \texttt{calib.yaml}, all with respect to the raw left RGB camera (\texttt{cam0}).}
\label{fig:calibration-graph}
\end{figure}

No dependable one-shot method calibrates all of these sensors together, so we calibrated sensor pairs and propagated the results through the rig (calibration graph in Fig.~\ref{fig:calibration-graph}). The pairs were calibrated in this order: camera intrinsics and IMU noise, the four cameras jointly (Kalibr), LiDAR--camera, then LiDAR--IMU.

Calibration values are given for three sessions: 2024-10, 2024-11 and 2025-07. The cameras were calibrated twice, in November 2024 for both 2024 sessions and in July 2025 (Table~\ref{tab:kalibr}). The 2024-10 session has its own LiDAR--camera rotation, because the cameras were moved between 24 October and 28 November 2024. Each sequence has its own \texttt{calib.yaml} with the values of its calibration session and the exact values its depth maps were made with, including the stereo rectification and its measured residuals. Cameras are indexed as \texttt{cam0} = RGB left, \texttt{cam1} = RGB right, \texttt{cam2} = event left and \texttt{cam3} = event right. A transform $\mathbf{T}_{a\,b}$ maps points from frame $b$ to frame $a$, $\mathbf{p}_a = \mathbf{T}_{a\,b}\,\mathbf{p}_b$, and the reference frame is the raw (unrectified) left RGB camera. The files also provide $\mathbf{T}_{\text{lidar,imu}}$ and the transform from the frame of \texttt{traj.txt} to the left RGB camera.

The intrinsic parameters of the cameras (focal lengths, optical centers and distortion coefficients) were first determined with the ROS camera calibration toolbox\endnote{\url{https://wiki.ros.org/camera_calibration}}, using a blinking virtual checkerboard displayed on a screen. The IMU intrinsics were estimated with the Allan Variance ROS toolbox\endnote{\url{https://github.com/ori-drs/allan_variance_ros}} on a 3-hour recording. The camera intrinsics released in \texttt{calib.yaml}, however, are those estimated jointly with the extrinsics by Kalibr~\citep{furgale2013unifiedkalibr} (pinhole model with radial-tangential distortion).

The extrinsics of the RGB and event cameras were estimated with Kalibr on a calibration target (Table~\ref{tab:kalibr}). This is routine for RGB cameras, but an event camera records nothing of a static target. We therefore converted the events into intensity frames at 5\,Hz with E2Calib~\citep{muglikar2021calibrate}\endnote{\url{https://github.com/uzh-rpg/e2calib}}, aligned with the calibration sequence by our hardware timing. The four cameras were then calibrated jointly in Kalibr, on an Aprilgrid ($6\times6$ tags of 7\,cm) in 2024 and on a checkerboard ($8\times11$ corners, 6\,cm squares) in 2025.

\begin{table}[t]
\centering
\caption{Kalibr camera calibration per session. Reprojection error per camera: standard deviation $\sigma_x$ / $\sigma_y$ in px (mean $<10^{-3}$\,px for every camera). The event cameras are calibrated on frames reconstructed from events with E2Calib. Baselines are the norm of the estimated translation.}
\label{tab:kalibr}
\footnotesize
\setlength{\tabcolsep}{4pt}
\begin{tabular}{@{}l c c@{}}
\toprule
\textbf{Camera} & \textbf{2024-10, 2024-11} & \textbf{2025-07} \\
\midrule
RGB left (\texttt{cam0})    & 0.77 / 0.84 & 0.28 / 0.20 \\
RGB right (\texttt{cam1})   & 0.82 / 0.74 & 0.41 / 0.26 \\
Event left (\texttt{cam2})  & 0.99 / 0.99 & 0.63 / 0.66 \\
Event right (\texttt{cam3}) & 0.93 / 0.91 & 0.56 / 0.47 \\
\midrule
RGB baseline   & 0.465\,m & 0.460\,m \\
Event baseline & 0.405\,m & 0.397\,m \\
Target & Aprilgrid $6\times6$, 7\,cm & checkerb. $8\times11$, 6\,cm \\
\bottomrule
\end{tabular}
\end{table}

Frames reconstructed from events have less contrast and sharpness than RGB images, and this shows in Table~\ref{tab:kalibr}. In the same optimization, the reprojection error of the event cameras is 0.1 to 0.25\,px larger than that of the RGB cameras in 2024, and 0.2 to 0.45\,px larger in 2025. All residuals stay below 1\,px. The 2025 calibration, made with a checkerboard, has lower residuals for all four cameras, and the stereo baselines of the two sessions agree within 8\,mm.

For the LiDAR--camera pair, we used the \textsl{livox\_camera\_calib} toolbox\endnote{\url{https://github.com/hku-mars/livox_camera_calib}}~\citep{yuan2021pixel}, which was designed for scanning LiDARs. A spinning LiDAR at rest scans the same lines over and over, so we moved the sensor slightly (e.g., with a small pitching motion) to fill the gaps between scan lines, and registered all points to the starting pose with the LiDAR--inertial odometry Faster-LIO~\citep{bai2022faster}. This compensates the motion during acquisition and gives a dense, motion-corrected point cloud. The toolbox extracts depth-continuous edges from this cloud and from the image of a scene with many edges, and estimates the transformation that minimizes the distance between the two sets of edges, taking the noise of both sensors into account. Using depth-continuous edges avoids the projection errors caused by occlusion boundaries.

For the 2024 sessions, the LiDAR--IMU extrinsic was estimated with GRIL-Calib~\citep{kim2024gril}\endnote{\url{https://github.com/Taeyoung96/GRIL-Calib}} on a figure-of-eight drive on flat ground, with the ground plane seen by the LiDAR and the orientation of the IMU (Madgwick filter~\citep{madgwick2010efficient}) as constraints.
It places the LiDAR at $(0.310, -0.079, -0.016)$\,m in the IMU frame, with a rotation of $0.79^\circ$. For the 2025-07 session, OA-LICalib~\citep{lv2022oalicalib} was run on a dedicated recording and places the LiDAR at $(0.317, -0.084, -0.023)$\,m, with a rotation of $1.62^\circ$. The two independent estimates of the lever arm agree within 1\,cm on every axis. The time lag between the LiDAR and INS timestamps was measured on the recorded data by aligning the turn rate of the LiDAR trajectory with that of the INS, and is given in \texttt{calib.yaml}.

\begin{table}[b!]
\centering
\caption{Sequences of SPECTRA by recording day. Duration in minutes, distance in kilometers, events in billions (both event cameras). Depth: frames with dense depth ground truth, fewer than the pairs because frames outside the LiDAR trajectory or without a confirmed LiDAR map have no depth (Section~\ref{sec:sequences}). Calib.: calibration session.}
\label{tab:cond_summary}
\footnotesize
\setlength{\tabcolsep}{3pt}
\resizebox{\columnwidth}{!}{%
\begin{tabular}{@{}l l r r r r r r l@{}}
\toprule
\textbf{Date} & \textbf{Conditions} & \textbf{Seq.} & \textbf{Min} & \textbf{km} & \textbf{Pairs} & \textbf{Depth} & \textbf{Ev. [B]} & \textbf{Calib.} \\
\midrule
2024-10-24 & dawn, low light & 2 & 1.2 & 0.51 & 1,495 & 1,480 & 0.68 & 2024-10 \\
2024-11-28 & night, suburbs & 1 & 1.1 & 0.31 & 1,261 & 1,252 & 0.34 & 2024-11 \\
2024-11-29 & day, tunnel, suburbs & 3 & 4.2 & 3.44 & 5,027 & 4,359 & 6.54 & 2024-11 \\
2025-07-22 & day, urban/suburban & 20 & 18.2 & 5.96 & 21,770 & 20,557 & 18.15 & 2025-07 \\
\midrule
\textbf{Total} & & \textbf{26} & \textbf{24.8} & \textbf{10.2} & \textbf{29,553} & \textbf{27,648} & \textbf{25.7} & \\
\bottomrule
\end{tabular}}
\end{table}

\subsection{Data sequences}\label{sec:sequences}
\begin{figure*}[t!]
    \centering
    \includegraphics[width=\linewidth]{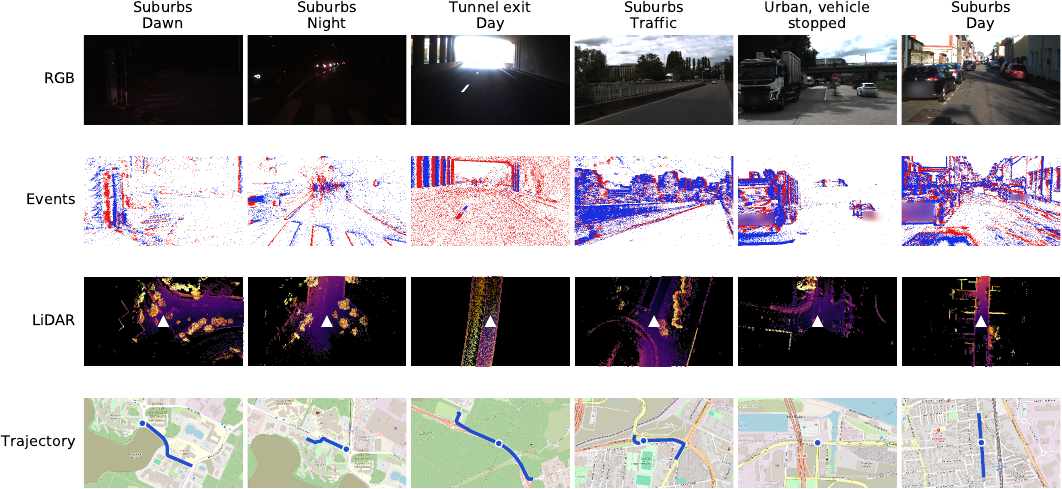}
        \caption{Scenarios in SPECTRA. One frame per condition, from top to bottom: left RGB image as recorded, 50\,ms window of left events ending at the trigger edge of the image (red: positive, blue: negative polarity), bird's-eye view of the LiDAR map around the vehicle (white triangle, color: height), and INS track of the sequence, ending at the dot (map data \copyright\ OpenStreetMap contributors).}
\label{fig:spectra_modalities_scenarios}
\end{figure*}
We recorded over 4\,TB of raw data with the rig mounted on the roof of a car, in urban, suburban and industrial areas. After post-processing and cleaning, only the sequences that passed the quality checks were kept. SPECTRA consists of 26 sequences recorded on 4 days between October 2024 and July 2025 (24.8\,min, 10.2\,km), captured in daylight, at dawn and at night, including tunnel sections. It contains 29,553 stereo RGB pairs, 29,656 LiDAR scans and 25.7 billion events. All sensors record throughout each sequence, but depth is given for 27,648 of the 29,553 pairs. The first and last few images of each sequence (166 in total, about 0.3\,s per sequence) lie before the first or after the last LiDAR pose, so no depth can be projected for them. A further 1,739 frames, mostly in tunnels and dense traffic, are left empty because their LiDAR map could not be confirmed on the live scan (Section~\ref{sec:depth_gt}). Their events and RGB images are still released. Table~\ref{tab:cond_summary} summarizes the sequences by recording day, and Fig.~\ref{fig:spectra_modalities_scenarios} shows one frame per condition.

The scenes range from fast runs through tunnels and along straight roads to dense urban driving with traffic lights, zebra crossings, junctions and roundabouts, and include vegetated roads. The events capture pedestrians, traffic signs and lights, cars, buses, scooters, bicycles, strollers and road markings. Besides driving, the sequences include stops (e.g., at a red light) during which only independently moving objects trigger events, which makes the data useful for moving-object detection and segmentation.
\subsection{Data structure}\label{sec:structure}
\begin{table}[t]
\centering
\caption{Content of a sequence folder. Images and depth layers are PNG files named by the image timestamp in nanoseconds. The depth layers are described in Section~\ref{sec:layers}.}
\label{tab:structure}
\footnotesize
\begin{tabularx}{\linewidth}{@{}l X@{}}
\toprule
\textbf{Path} & \textbf{Content} \\
\midrule
\texttt{calib.yaml} & calibration of the sequence: intrinsics, extrinsics, rectification, LiDAR--IMU time lag \\
\texttt{pairs.csv} & left--right RGB pairs with both timestamps \\
\texttt{rgb/left/}, \texttt{rgb/right/} & unrectified RGB images, $1280\times720$ \\
\texttt{events/left.h5}, \texttt{right.h5} & event streams, HDF5 \\
\texttt{events/trigger.txt} & trigger edges, two per 50\,ms cycle \\
\texttt{lidar\_ins/scans.pcd} & accumulated LiDAR map, PCD \\
\texttt{lidar\_ins/traj.txt} & LiDAR pose at each scan (20\,Hz) \\
\texttt{lidar\_bin/lidar/} & raw LiDAR scans (20\,Hz), not deskewed, float32 $x\,y\,z$ and intensity \\
\texttt{lidar\_bin/column\_t\_ns.npy} & time of each scan column, for deskewing \\
\texttt{depth/dense/}, \dots & the five depth layers \\
\texttt{depth/frames.csv} & per-frame diagnostics of the depth \\
\texttt{depth/meta.json} & encodings and rectified intrinsics \\
\texttt{preview/} & quick-look videos of the RGB and event streams \\
\texttt{raw/<id>.bag} & ROS bag of the recording, without the camera images \\
\bottomrule
\end{tabularx}
\end{table}
The release contains one folder per sequence, named after the local start time of its recording (\texttt{YYYY-MM-DD-HH-MM-SS}), and a file \texttt{sequences.csv} that lists the lighting, scene tags, speed statistics and frame counts of every sequence. All sequence folders share the layout of Table~\ref{tab:structure}. A depth frame has the same name as its left RGB image, and the right image of each pair is found through \texttt{pairs.csv}. The events of each camera are released in the HDF5 layout of DSEC~\citep{Gehrig2021} (\texttt{x}, \texttt{y}, \texttt{p}, \texttt{t}, \texttt{ms\_to\_idx}, \texttt{t\_offset}), so that existing event pipelines read them without conversion. The raw recordings are released as ROS bags (the recording format of ROS, which stores every sensor message with its timestamp), without the camera image topics: the released images replace them.

\section{Ground-truth generation}\label{sec:depth_gt}

\subsection{LiDAR-to-camera projection and pose ground truth}
\begin{figure}[b!]
  \centering
    \includegraphics[width=0.42\textwidth]{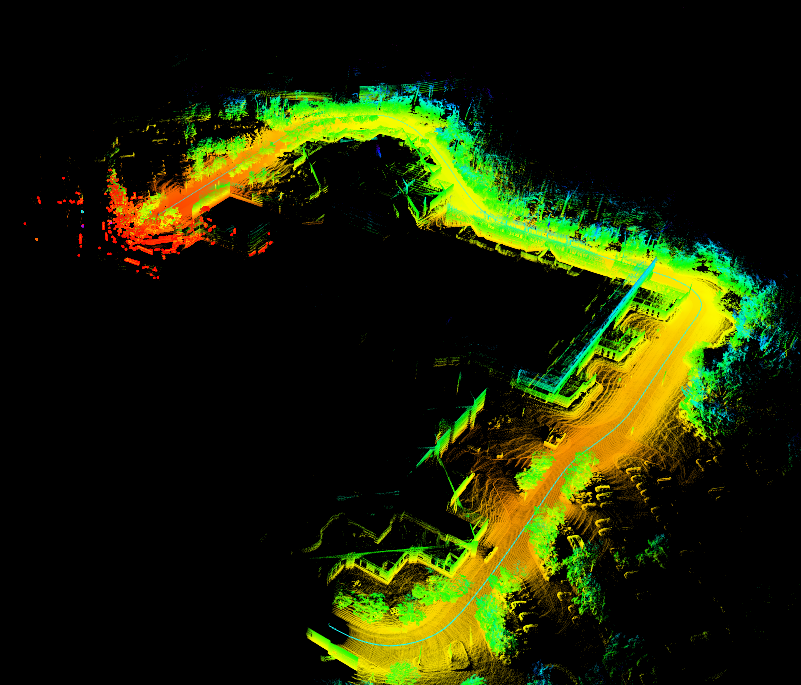}
  \caption{Point cloud used to generate the depth ground truth via reprojection into the camera views. The trajectory of the vehicle (estimated by LiDAR--inertial odometry) is also shown in the figure, in light blue.}
  \label{fig:pointcloud}
\end{figure}

Faster-LIO~\citep{bai2022faster}, a LiDAR--inertial odometry, turns each LiDAR sweep into a motion-compensated point cloud with its pose (Fig.~\ref{fig:pointcloud}). We accumulated successive sweeps into a map of the sequence and projected it into the rectified left RGB camera with the calibrated intrinsics and extrinsics, after interpolating the poses to the image timestamp. Each image thus receives a depth map in its own camera frame.

LiDAR--inertial odometry is precise over short distances but drifts over long ones, most of all in tunnels, where scan matching is poorly constrained along the corridor. The released trajectory therefore anchors the Faster-LIO poses to the iXblue ATLANS~A7, a high-grade INS with fiber-optic gyroscopes and RTK corrections. Both are combined in a pose graph with a node every 0.2\,s: Faster-LIO gives the relative motion between consecutive nodes, and the INS gives the absolute position of every node, moved to the LiDAR with the calibrated lever arm and time lag. During a GNSS outage, such as in a tunnel, the INS continues by dead reckoning, so the trajectory stays anchored where LiDAR odometry alone drifts (Table~\ref{tab:bench_vo}). The trajectory is released as \texttt{traj.txt}, with one LiDAR pose per scan, in a local east-north-up frame whose geographic origin is given in the file. The map \texttt{scans.pcd} is rebuilt in the same frame from the raw scans (points from 1.5 to 150\,m, one point per 5\,cm cell). To check that LiDAR odometry and INS are combined consistently, we withheld the INS in alternating 10\,s blocks, which the trajectory then had to bridge with LiDAR odometry alone. It stays within 0.13\,m of the withheld INS positions (median over the sequences), and within 0.73\,m in the worst case, a tunnel.

The projected map is then aligned with the raw LiDAR sweep closest to each image (map-to-sweep alignment). The map is built with an online-estimated LiDAR--IMU extrinsic and can be slightly rotated with respect to the sweeps, whereas the position of a raw sweep in the image depends only on the LiDAR--camera calibration. A per-sequence shift, together with its slow drift within the sequence, is estimated over up to 400 frames and applied to the map only along the axes where it is well determined.

Once projected, the map is sparse, and points of hidden surfaces (e.g., a wall behind a parked car or foliage) can show through the gaps between nearer points. They are removed with the screen-space visibility operator of \citet{pintus2011} in an 11$\times$11\,px window: a point is removed when nearer points surround it on all sides, whereas points at depth edges or on slanted surfaces such as the road are kept. The window is sized for the long focal length of the cameras (1746\,px), which spreads the projected points farther apart.
FoundationStereo~\citep{wen2025foundationstereo} is not used to produce depth. It is used only as an independent check of the LiDAR--camera alignment and of the labels (Section~\ref{sec:qa}).

An accumulated map either omits independently moving objects or leaves trails where they passed. For every image, the map is compared with the raw sweep whose pass over the camera is closest in time (at most 60\,ms). Map points in front of the surface that the sweep currently sees are trails and are removed. Vehicle and person regions whose map points disagree with the sweep are treated as moving: their map points are replaced by the sweep points, and the corresponding pixels are marked in the \texttt{moving} layer. Parked objects keep the denser map.

\subsection{Semantic segmentation}
We segmented the left RGB images using DeepLabV3+~\citep{chen2018encoder} with a public MMSegmentation checkpoint trained on Mapillary Vistas~\citep{neuhold2017mapillary}, and warped the label maps into the rectified frame of the depth maps. The classes that Mapillary Vistas shares with Cityscapes~\citep{cordts2016cityscapes} are kept, and the other pixels (e.g., curbs and lane markings) are treated as unlabeled. This produced a semantic label map:
\begin{equation}
S:\Omega \to \{1,\dots,C\},
\end{equation}
with $C=19$ classes (e.g., road, vehicle, pedestrian). For label propagation, each class is split into connected components, so that the fill operates at the instance level, and we denote by $\Omega_c\subset\Omega$ the region (class or instance) assigned to the label $c$. The segmentation is used only by the depth fill and is not yet part of the release.

\subsection{Segmentation-guided densification} \label{sec:densify}
Fig.~\ref{fig:densification-pipeline} gives a schematic overview of the method, and Fig.~\ref{fig:fill} illustrates it on one frame. Within a semantic region $\Omega_c$, the depth of a pixel $p$ is computed only from LiDAR points of the same region, so that depth does not leak across object boundaries. Road, sidewalk and terrain count as one ground surface.
For each pixel, a local plane in inverse depth is fitted to the 12 nearest points of its region, a number validated experimentally, with weights that decay smoothly to zero.
This model is exact on planar surfaces such as roads, walls and vehicle sides. When the plane is poorly determined (all points on one scan line or on one side of $p$), a weighted mean is used instead, and the value is kept within the range of the supporting points. Points whose color differs from that of the pixel receive a lower weight, and a region with fewer than 3 LiDAR points of its own is left empty.

Finally, a release cut keeps the depth of a pixel only if a measured point of its own object lies within 8\,px (24\,px on moving objects), and limits depth to 50\,m. Frames whose map could not be confirmed on the live sweep (1,739 of 29,387, i.e., 5.9\,\%) are left empty, which leaves the 27,648 depth frames of the release.

\begin{figure}[t!]
\centering
\begin{tikzpicture}[
  font=\scriptsize, node distance=0.28cm,
  box/.style={draw=black!65, rounded corners=2pt, fill=black!3, align=center, text width=3.3cm, minimum height=0.62cm},
  data/.style={draw=NavyBlue, rounded corners=2pt, fill=NavyBlue!6, align=center, text width=3.3cm, minimum height=0.62cm},
  arr/.style={-{Latex[length=1.6mm]}, draw=black!70}]
  \node[data] (in) {LiDAR sweeps + INS/IMU};
  \node[box, below=of in] (lio) {Faster-LIO:\\map and poses};
  \node[box, below=of lio] (proj) {Project map onto the\\rectified left RGB image};
  \node[box, below=of proj] (m2s) {Map-to-sweep alignment\\(raw sweep nearest the image)};
  \node[box, below=of m2s] (vis) {Visibility (occlusion) filter};
  \node[box, below=of vis] (mov) {Moving objects: trails removed,\\movers taken from the live sweep};
  \node[box, below=of mov] (fill) {Segmentation-guided fill\\(DeepLabV3+, Mapillary)};
  \node[box, below=of fill] (cut) {Release cut: 50\,m, support\\$\le$8\,px (24\,px moving)};
  \node[data, below=of cut] (out) {\texttt{dense}, \texttt{sparse}, \texttt{support},\\\texttt{moving}, \texttt{disparity}};
  \foreach \a/\b in {in/lio, lio/proj, proj/m2s, m2s/vis, vis/mov, mov/fill, fill/cut, cut/out} \draw[arr] (\a) -- (\b);
\end{tikzpicture}
\caption{Pipeline for the dense depth ground truth. Every step runs per image, in the rectified left RGB frame. The raw LiDAR sweep nearest each image is used twice: to align the accumulated map and to keep moving objects at their current position.}
\label{fig:densification-pipeline}
\end{figure}
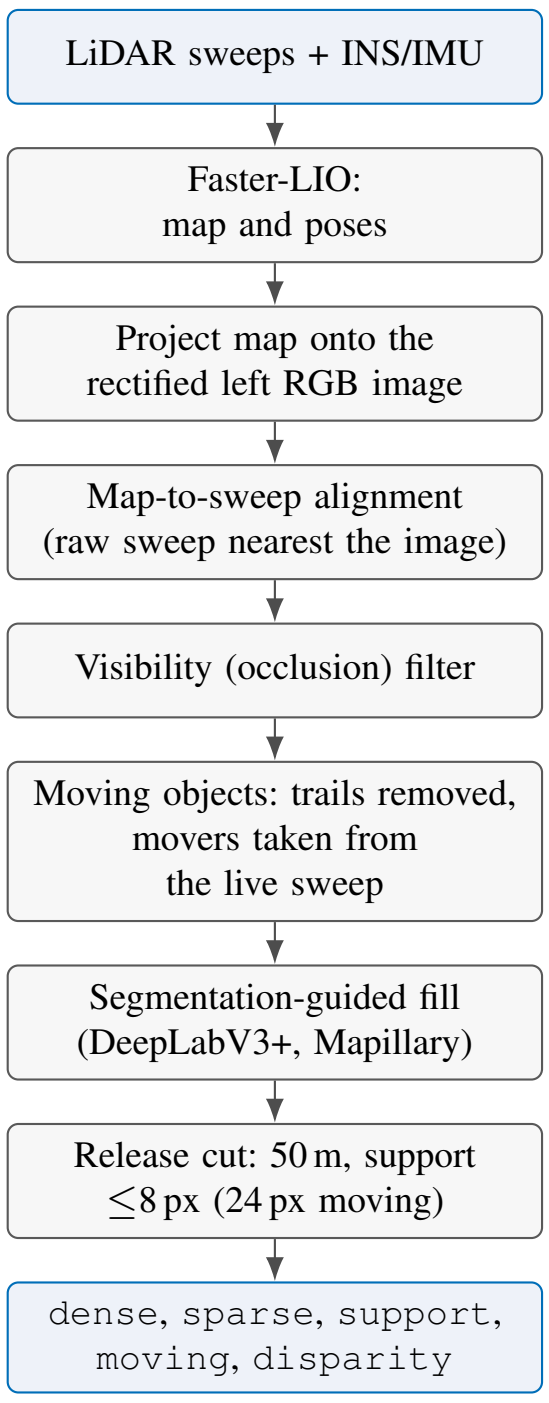
\begin{figure*}[t]
  \centering
  \includegraphics[width=\textwidth]{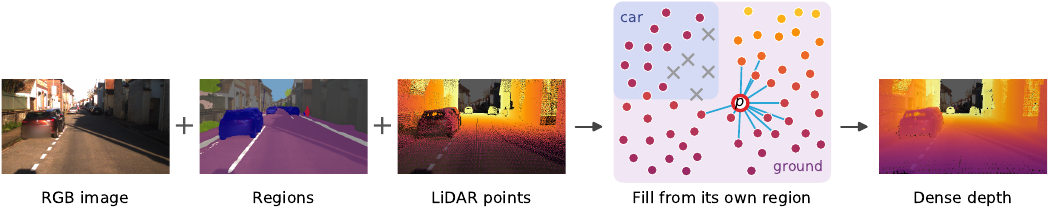}
  \caption{Segmentation-guided fill. The rectified RGB image, its segmentation regions (road, sidewalk and terrain form one ground region) and the measured LiDAR points are combined. A missing pixel $p$ takes its depth only from the 12 nearest measured points of its own region (lines), so the points of another object (crossed) do not leak into it. Frame of sequence \texttt{2024-11-29-11-27-15}, depth shown with the inferno color map on a log scale from 2\,m (dark purple) to 50\,m (yellow).}
  \label{fig:fill}
\end{figure*}

\subsection{Released depth layers}\label{sec:layers}
\begin{figure*}[t]
  \centering
  \includegraphics[width=1\textwidth]{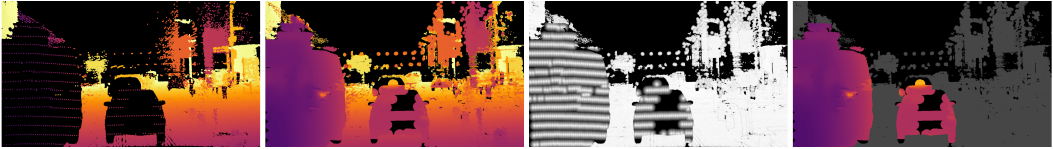}
    \caption{Four of the released depth layers for one frame of sequence \texttt{2025-07-22-16-10-38}, in the rectified left RGB frame, from left to right. (a) Measured LiDAR points (\texttt{sparse}, enlarged for display). (b) Dense depth ground truth (\texttt{dense}). (c) \texttt{support}: white = measured, darker = farther from the nearest measured point the value was filled from. (d) Pixels of the \texttt{moving} layer, in color, on vehicles that the live LiDAR sweep sees moving. Depth shown with the inferno color map on a log scale from 2\,m (dark purple) to 50\,m (yellow), black: no depth.}
  \label{fig:layers}
\end{figure*}

Each depth frame is released as five aligned PNG images in the rectified left RGB frame, named by the image timestamp:
\begin{itemize}
  \item \texttt{dense}: dense depth ground truth, 16-bit, meters = value/256, 0 = no depth.
  \item \texttt{sparse}: the measured LiDAR points only, same encoding.
  \item \texttt{support}: 8-bit, 0 = measured point, 1--254 = filled pixel (distance in px to the nearest measured point it was filled from), 255 = no depth.
  \item \texttt{moving}: 8-bit, 255 = depth on an object that the live LiDAR sweep sees moving.
  \item \texttt{disparity}: 16-bit stereo disparity of the rectified left image, pixels = value/64, 0 = none, computed from \texttt{dense} as $d = fB/Z$, with the focal length $f$ and the baseline $B$ taken from the rectified projection matrices in \texttt{calib.yaml}.
  A pixel $(x, y)$ of the rectified left image matches $(x-d, y)$ in the rectified right image, which also allows labels to be transferred between the two RGB cameras.
\end{itemize}
The support layer lets users decide how much of the fill to trust. For evaluation, \texttt{sparse} or \texttt{dense} restricted to \texttt{support}$\,\le 2$ are suited. For training, \texttt{dense} can be used with a looser threshold. Each sequence also comes with a per-frame table (\texttt{frames.csv}) and a description of the rectification and encodings (\texttt{meta.json}). Figure~\ref{fig:layers} shows four of the layers on a frame with moving vehicles.

\begin{table}[t]
\centering
\caption{Evaluation of the depth fill on withheld LiDAR points. Part of the measured LiDAR is withheld (random pixels, or square blocks of 9, 25 and 61\,px), the frame is filled from the rest, and the fill is compared with the withheld points. Frame-weighted means over the 26 sequences (746 frames, before the 50\,m release cut). $\delta_{10}$: share of filled points within 10\,\% of the LiDAR depth.}
\label{tab:holdout}
\footnotesize
\setlength{\tabcolsep}{4pt}
\begin{tabular}{@{}l r r r r@{}}
\toprule
\textbf{Withheld} & \textbf{Filled} & $\bm{\delta_{10}}$ & \textbf{AbsRel} & \textbf{RMSE [m]} \\
\midrule
pixels        & 0.999 & 0.924 & 0.033 & 4.30 \\
blocks 9\,px  & 0.998 & 0.911 & 0.039 & 4.73 \\
blocks 25\,px & 0.990 & 0.890 & 0.050 & 5.35 \\
blocks 61\,px & 0.962 & 0.823 & 0.073 & 6.68 \\
\bottomrule
\end{tabular}
\end{table}

Table~\ref{tab:holdout} evaluates the fill against withheld LiDAR points. The fill covers almost every withheld pixel, and 96\,\% of them in the largest blocks. Its error grows as the withheld points lie farther from the measured ones: the AbsRel rises from 0.033 for single pixels to 0.073 for blocks of 61\,px, and $\delta_{10}$ falls from 0.924 to 0.823. This evaluation measures the fill only: a misplaced LiDAR point is wrong in the reference as well.
\section{Quality assurance}\label{sec:qa}

\begin{figure*}[t]
  \centering
  \includegraphics[width=\textwidth]{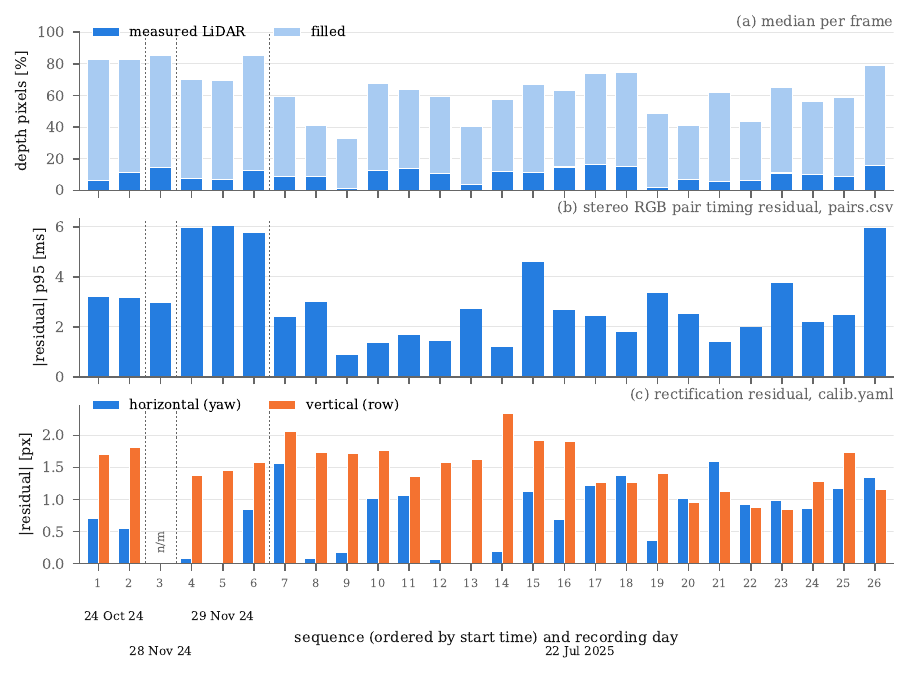}
  \caption{Per-sequence quality checks on the 26 released sequences, ordered by start time and grouped by recording day. (a) Median share of image pixels with depth per frame, split into measured LiDAR points and filled pixels. (b) 95th percentile of the absolute stereo pair timing residual from \texttt{pairs.csv}. (c) Residual horizontal and vertical offsets after rectification, from \texttt{calib.yaml} (n/m: horizontal offset not measurable on the night sequence).}
  \label{fig:qa}
\end{figure*}

Every sequence of the release passed the same set of checks, run on the released files. Figure~\ref{fig:qa} summarizes the per-sequence results.

Of the more than 4\,TB of raw data recorded, only the 26 sequences that passed these checks are released, each with a verified calibration, a complete set of files and a checked depth.

An automatic audit verifies that each of the 26 sequences holds the raw bag, both event streams, the trigger file, the stereo images, the LiDAR map, the trajectory, the depth layers, \texttt{pairs.csv} and a \texttt{calib.yaml} consistent with its calibration. Every archive is listed with its size and SHA-256 checksum in \texttt{FILES.json}, and every unpacked file in \texttt{SHA256SUMS}.

The trigger edges recorded by the event cameras have a period between 49.998 and 50.000\,ms in every sequence, and the interval between the two edges of each pulse is constant at 24.991\,ms in day, night and tunnel sequences alike. The edges therefore come from the GPS-aligned trigger, not from an exposure signal, whose length would vary with the light.

Both RGB cameras are triggered by the same pulse, so each left image has one right partner. In \texttt{pairs.csv}, each left image is paired with the right image of the same pulse, found from the timestamps after removing the typical left--right offset of the sequence. The file also gives how far the offset of each pair deviates from this typical value, so that pairs with a timing glitch can be detected and discarded. Over the 29,553 pairs, this deviation has a median of 0.64\,ms, a 95th percentile of 4.0\,ms and a 99th percentile of 6.8\,ms (Fig.~\ref{fig:qa}b).

The residual horizontal and vertical offsets between the rectified left and right images are measured on the data of each sequence against its depth maps and stored in its \texttt{calib.yaml} (Fig.~\ref{fig:qa}c): at most 1.5\,px horizontally on 23 sequences (1.6\,px on 2), and 0.9 to 2.4\,px vertically (3.2\,px at night). The event pair was checked in the same way, by aligning left and right event windows of the same 20\,ms with the disparity predicted by the depth maps: with the released extrinsics, the remaining offset is within 1.5\,px at full resolution.

For the calibration itself, the Kalibr reprojection errors are below 1\,px for all cameras and recording periods (Table~\ref{tab:kalibr}), and the two independent LiDAR--IMU calibrations agree within 1\,cm on the lever arm (Section~\ref{dataset}).

A frame keeps its depth only if the projected map is confirmed on the live LiDAR sweep, and 1,739 of 29,387 frames (5.9\,\%) were left empty for this reason. On the released frames, sampled every 25th frame, the median frame has depth on 63\,\% of its pixels: 10.4\,\% of the image are measured LiDAR points, and 46\,\% are measured or within 2\,px of a measured point (Fig.~\ref{fig:qa}a). The per-sequence median coverage ranges from 33\,\% in dense stop-and-go traffic to 85\,\%. The accuracy of the fill itself is reported in Table~\ref{tab:holdout}.

Two checks test the labels. First, a consistency check: the released \texttt{dense} depth ($\texttt{support}\le 2$, up to 50\,m) was compared with the raw LiDAR scan closest in time to the image, without any accumulation, on every 25th frame. Of the compared pixels, 91\,\% are within 10\,\% of the raw scan (85\,\% within 5\,\%), with 83 to 97\,\% per sequence and 98\,\% on the pixels of the \texttt{moving} layer, which come from this scan by construction. Most of the remaining disagreements lie at depth edges, where one pixel sees two surfaces and neither the label nor a single scan has a unique value. Excluding the pixels within 3\,px of a depth edge (20\,\% of the depth pixels, a band computed from \texttt{dense} alone) raises the agreement to 97.8\,\%. Second, an independent check: FoundationStereo~\citep{wen2025foundationstereo}, an RGB stereo network not trained on SPECTRA, was run on the RGB pairs of the same frames whose two images were exposed together (all 2024 pairs, and 2025 pairs with an offset of at most 5\,ms). Of the compared pixels, 91 to 93\,\% are within 25\,\% of the labels.

\section{Baselines}\label{sec:eval_metric}

This section shows how the released data can be used. We evaluate existing methods with their public checkpoints on the released files and, for stereo event depth, also after fine-tuning on SPECTRA.

\subsection{Monocular metric depth}
We run Depth Anything 3 with its public metric checkpoint (DA3METRIC-LARGE)~\citep{lin2026da3} on the released left RGB images, rectified with \texttt{calib.yaml} into the frame of the depth labels. The network output is converted to meters with the rectified focal length, as specified by its authors. Evaluating one frame in 25 gives 1,099 frames over the 26 sequences.

The reference is the dense depth layer (\texttt{dense}), restricted to the pixels that are measured or within 2\,px of a measured point (\texttt{support}$\,\le 2$) and to depths of at most 50\,m. We report AbsRel, RMSE and the share of pixels with $\max(\hat{z}/z, z/\hat{z})<1.25$ ($\delta_1$), both on the metric prediction and after per-frame median scaling. The comparison separates the error in scale from the error in structure. The pixels of the \texttt{moving} layer are evaluated separately.

\begin{table}[t!]
\centering
\caption{Zero-shot monocular metric depth (Depth Anything 3, metric model) on SPECTRA, per condition. Reference: \texttt{dense} with \texttt{support}$\,\le 2$, up to 50\,m. RMSE in meters. Scale: median of reference/prediction. Median-scaled: after per-frame median scaling. Moving pixels: pixels of the \texttt{moving} layer, median-scaled with the scale of the whole frame, their own scale in the last column.}
\label{tab:bench_depth}
\footnotesize
\setlength{\tabcolsep}{3pt}
\begin{tabular}{@{}l r c c c c c c@{}}
\toprule
 & & \multicolumn{3}{c}{\textbf{Metric prediction}} & \multicolumn{2}{c}{\textbf{Median-scaled}} & \\
\cmidrule(lr){3-5}\cmidrule(lr){6-7}
\textbf{Condition} & \textbf{Frames} & \textbf{AbsRel} & \textbf{RMSE} & $\bm{\delta_1}$ & \textbf{AbsRel} & $\bm{\delta_1}$ & \textbf{Scale} \\
\midrule
Day 2024   & 47  & 0.106 & 5.0  & 0.930 & 0.066 & 0.942 & 0.94 \\
Day 2025   & 817 & 0.227 & 12.0 & 0.858 & 0.215 & 0.871 & 1.04 \\
Dawn       & 58  & 0.210 & 9.3  & 0.797 & 0.133 & 0.877 & 0.90 \\
Night      & 50  & 0.284 & 8.4  & 0.587 & 0.129 & 0.830 & 0.83 \\
Tunnel     & 127 & 0.205 & 9.8  & 0.847 & 0.117 & 0.905 & 0.90 \\
\midrule
All        & 1,099 & 0.221 & 11.1 & 0.844 & 0.189 & 0.876 & 1.01 \\
Moving pixels & 644 & 0.094 & 2.6 & 0.933 & 0.093 & 0.922 & 1.04 \\
\bottomrule
\end{tabular}
\end{table}

The results differ clearly between conditions (Table~\ref{tab:bench_depth}). In daylight, 86 to 93\,\% of the pixels are within 25\,\% of the reference, whereas at night $\delta_1$ drops to 0.59. At dawn, at night and in tunnels, the network overestimates depth by 11 to 20\,\% (scale 0.83 to 0.90), and median scaling removes most of this gap. Low light thus mainly degrades the metric scale of the monocular network, less so the scene structure. The mean errors of the 2025 sequences are dominated by a few stationary and stop-and-go sequences, in which 8 to 12\,\% of the evaluated pixels, mostly on distant structures, differ from the reference by more than a factor of two. For these sequences, the robust $\delta_1$ is the more informative metric. On the pixels of the \texttt{moving} layer, the prediction agrees better with the reference than on the whole image (AbsRel 0.094, $\delta_1$ 0.93) and is close to metric (scale 1.04). These labels come from the live LiDAR sweep rather than from the accumulated map, and their agreement with an independent estimate is consistent with moving objects being labeled without the trails of an accumulated map.

\subsection{LiDAR odometry and trajectory reference}
We run KISS-ICP~\citep{vizzo2023kissicp} with its default parameters and per-point deskewing on the raw LiDAR scans of the released bags. Its trajectory and the LiDAR--inertial trajectory of Faster-LIO~\citep{bai2022faster}, taken before its anchoring to the INS, are both evaluated against the positions of the RTK-aided INS recorded in the same bags. The LiDAR poses are moved to the INS reference point with the released $\mathbf{T}_{\text{lidar,imu}}$. A constant time offset between the two trajectories is estimated together with the alignment.

We report the absolute trajectory error (ATE, RMSE of positions after a rigid $SE(3)$ alignment of the whole sequence) and the relative position error over 100\,m segments (RPE$_{100}$, in \% of the segment length) after the same alignment. The heading drift (Rot$_{100}$, in degrees per 100\,m) compares the change of heading over the same segments with the attitude measured by the INS. Since a change of heading does not depend on the mounting rotation between the LiDAR and the INS, this metric involves no extrinsic rotation.

\begin{table}[b!]
\centering
\caption{LiDAR odometry against the RTK-aided INS. KISS-ICP (default parameters) and Faster-LIO, the LiDAR--inertial odometry from which the released trajectory is built. Median over the sequences of each condition. RPE$_{100}$ and Rot$_{100}$ (heading drift against the INS attitude) are computed on sequences longer than 150\,m (19 of 26).}
\label{tab:bench_vo}
\footnotesize
\setlength{\tabcolsep}{2pt}
\begin{tabular}{@{}l r r c c c c c c@{}}
\toprule
 & & & \multicolumn{3}{c}{\textbf{KISS-ICP}} & \multicolumn{3}{c}{\textbf{Faster-LIO}} \\
\cmidrule(lr){4-6}\cmidrule(lr){7-9}
\textbf{Condition} & \textbf{Seq.} & \textbf{km} & \textbf{ATE} & \textbf{RPE$_{100}$} & \textbf{Rot$_{100}$} & \textbf{ATE} & \textbf{RPE$_{100}$} & \textbf{Rot$_{100}$} \\
 & & & [m] & [\%] & [$^\circ$] & [m] & [\%] & [$^\circ$] \\
\midrule
Day 2024 & 1  & 0.42 & 5.36 & 6.4 & 4.17 & 0.65 & 0.8 & 0.34 \\
Day 2025 & 20 & 5.99 & 1.50 & 3.7 & 1.60 & 0.45 & 0.9 & 0.62 \\
Dawn     & 2  & 0.51 & 2.05 & 5.0 & 1.60 & 1.11 & 2.7 & 1.27 \\
Night    & 1  & 0.31 & 1.13 & 1.3 & 0.46 & 0.92 & 1.5 & 0.56 \\
Tunnel   & 2  & 3.03 & 29.83 & 13.4 & 1.72 & 5.62 & 3.0 & 1.29 \\
\midrule
All      & 26 & 10.25 & 2.10 & 5.0 & 1.65 & 0.59 & 1.0 & 0.65 \\
\bottomrule
\end{tabular}
\end{table}

On most of the dataset, LiDAR--inertial odometry alone is accurate (Table~\ref{tab:bench_vo}). Faster-LIO has a median ATE of 0.59\,m against the INS and a relative error below 2\,\% on 14 of the 19 sequences longer than 150\,m. KISS-ICP, run without any tuning, reaches a median ATE of 2.10\,m and drifts more, with one divergence in a stop-and-go urban sequence (ATE 83\,m). The heading drift ranks the two methods in the same order, with a median of 0.65$^\circ$ per 100\,m for Faster-LIO and 1.65$^\circ$ for KISS-ICP. Because the INS measures its attitude with fiber-optic gyroscopes, SPECTRA provides a reference for the orientation as well as for the position. The two tunnel sequences are the hardest case for both methods. Inside the tunnel, the LiDAR sees a long corridor with almost no structure along the driving direction, and scan matching is poorly constrained, while the INS keeps its position estimate through the GNSS outage. These sequences are the most demanding part of SPECTRA for LiDAR odometry and a natural test case for methods that combine LiDAR with cameras, events or inertial data. They are also why the released trajectory is anchored to the INS (Section~\ref{sec:depth_gt}).

\subsection{Stereo event depth}
Stereo event depth is the main target of SPECTRA. We run SE-CFF~\citep{nam2022stereo} with its public checkpoint trained on DSEC, without any change, on the same 1,099 frames as above. The events are rectified with the event stereo rectification of \texttt{calib.yaml}, downscaled by two and centered in the $640\times480$ input of the network, which brings the disparity range close to that of DSEC. As in the public configuration of SE-CFF, the input is the last five million events before the trigger edge of each image. The reference disparity is the released \texttt{dense} depth with \texttt{support}$\,\le 2$ and up to 50\,m, moved into the rectified left event frame with the released extrinsics.

To test the labels for training, we split the sequences into 18 for training and 8 for testing. The test sequences cover every condition and include the only night sequence and the only 2024 daytime sequence, so these two conditions are not seen in training. SE-CFF is fine-tuned from the DSEC checkpoint on every fifth image of the training sequences (3,363 frames) with the loss and optimizer of its public code ($288\times480$ crops, batch size 2, learning rate $10^{-4}$). We trained it twice, for two and for eight epochs, with each length fixed before evaluation (about two and seven and a half hours on one laptop GPU). As a reference without learning, we run semi-global matching (OpenCV StereoSGBM), a classical stereo method designed for frames, on images of the events of the last 100\,ms, in the same geometry. It shows what a standard frame method achieves on event images, without a learned event representation. The window length was chosen on separate frames.

We use the metrics of the DSEC benchmark~\citep{Gehrig2021}: the mean absolute disparity error (MAE), the share of pixels with an error larger than 1 and 2\,px (1PE, 2PE) and the RMSE, in pixels of the network input, on all pixels with a reference. $\delta_1$ is computed on the depth, as for the monocular baseline.

\begin{table*}[t]
\centering
\caption{Stereo event depth on the 8 test sequences not used for training (every 25th image, 432 frames), per condition, with the metrics of the DSEC benchmark. Disparity errors in pixels at half resolution. SGM: semi-global matching without learning, evaluated on the pixels it predicts (Pred.: share of the reference pixels). SE-CFF: DSEC checkpoint, used as is (zero-shot) and fine-tuned for eight epochs on the 18 training sequences of SPECTRA. Bold: better of the two SE-CFF models.}
\label{tab:bench_event}
\footnotesize
\setlength{\tabcolsep}{4pt}
\begin{tabular}{@{}l r c c c c c c c c c c@{}}
\toprule
 & & \multicolumn{4}{c}{\textbf{SGM (no learning)}} & \multicolumn{3}{c}{\textbf{SE-CFF zero-shot}} & \multicolumn{3}{c}{\textbf{SE-CFF fine-tuned, 8 epochs}} \\
\cmidrule(lr){3-6}\cmidrule(lr){7-9}\cmidrule(l){10-12}
\textbf{Condition} & \textbf{Frames} & \textbf{Pred.} & \textbf{MAE} & \textbf{1PE [\%]} & $\bm{\delta_1}$ & \textbf{MAE} & \textbf{1PE [\%]} & $\bm{\delta_1}$ & \textbf{MAE} & \textbf{1PE [\%]} & $\bm{\delta_1}$ \\
\midrule
Day 2024$^\ast$ & 47  & 50\,\% & 3.49 & 59.9 & 0.880 & 1.99 & \textbf{49.3} & 0.939 & \textbf{1.53} & 52.8 & \textbf{0.959} \\
Day 2025 & 223 & 47\,\% & 4.80 & 62.5 & 0.723 & 4.33 & 64.5 & 0.746 & \textbf{2.69} & \textbf{50.7} & \textbf{0.813} \\
Dawn     & 55  & 31\,\% & 9.87 & 71.7 & 0.654 & 2.71 & \textbf{56.7} & 0.891 & \textbf{2.17} & 59.6 & \textbf{0.893} \\
Night$^\ast$ & 50  & 24\,\% & 18.79 & 87.5 & 0.499 & 6.51 & 82.5 & 0.720 & \textbf{4.56} & \textbf{75.3} & \textbf{0.740} \\
Tunnel   & 57  & 45\,\% & 4.09 & 68.3 & 0.792 & 2.12 & 55.2 & 0.938 & \textbf{1.39} & \textbf{49.9} & \textbf{0.953} \\
\midrule
All      & 432 & 41\,\% & 6.32 & 66.1 & 0.727 & 3.89 & 63.2 & 0.809 & \textbf{2.60} & \textbf{55.9} & \textbf{0.847} \\
\bottomrule
\multicolumn{12}{@{}l}{\scriptsize $^\ast$\,Condition not present in the training sequences.}
\end{tabular}
\end{table*}

Over the whole test set, fine-tuning on SPECTRA improves the stereo event network on every metric (Table~\ref{tab:bench_event}, row All). Only the 1PE of the 2024 daytime and dawn sequences is slightly higher after fine-tuning. After eight epochs, the MAE falls from 3.89 to 2.60\,px (by 33\,\%), the RMSE from 8.01 to 5.46\,px and the share of pixels above 2\,px from 43.6 to 34.3\,\%, and the MAE is lower on 402 of the 432 test frames. Two epochs already lower the MAE to 3.32\,px. The MAE decreases in every condition: by 38\,\% on the 2025 daytime sequences and by 34\,\% in the tunnel, and also on the night and 2024 daytime sequences, which are absent from the training set (from 6.51 to 4.56\,px at night). Night remains the hardest part of SPECTRA.

Since the network is trained on the dense labels, a better score on these labels could in principle reflect a better imitation of their interpolation. Scored on the measured LiDAR points only (the \texttt{sparse} layer), which contain no fill, fine-tuning still lowers the MAE from 3.57 to 2.56\,px (by 28\,\%), raises $\delta_1$ from 0.808 to 0.837 and improves 396 of the 432 frames. Training on the dense labels therefore improves the depth at the real measurements.

Zero-shot, on all 1,099 frames of the dataset, SE-CFF reaches an MAE of 3.71\,px, a 1PE of 56.9\,\% and a $\delta_1$ of 0.821. A network trained on DSEC thus transfers to SPECTRA much better than the stereo event network of \citet{tulyakov2019learning}, trained on MVSEC, transfers to DSEC (MAE 13.0\,px, 1PE 85.9\,\%, as reported by \citet{Gehrig2021}). It remains far from its in-domain accuracy on DSEC (MAE 0.52\,px, 1PE 9.6\,\%~\citep{nam2022stereo}), as expected for a network used outside its training domain, with other sensors, calibration and conditions. Fine-tuning on SPECTRA closes part of this gap (Table~\ref{tab:bench_event}). Semi-global matching without learning predicts a disparity on only 41\,\% of the reference pixels of the test frames (24\,\% at night) and is less accurate even on these pixels. SPECTRA is therefore a demanding domain for stereo event depth, with per-condition results for illumination, scene density and motion, and labels that can be used directly for training.

The three baselines show how SPECTRA can be used. Public checkpoints run on the released files without conversion, and their results can be broken down by condition (day, dawn, night and tunnels). The INS trajectory is a reference for LiDAR odometry, in position and orientation. The dense labels can be used for training: fine-tuning reduces the disparity error of a stereo event network by 33\,\% on test sequences not used for training, including night sequences.

\section{Discussion} \label{discussion}
Depth maps derived from accumulated LiDAR maps often lack moving objects, because odometry and point-cloud registration filter them out or misalign them, and such labels miss a large part of the scene dynamics. For training a depth network, plausible depth on moving objects matters more than the highest metric accuracy: the objects are visible in the RGB and event streams, and they need a depth for the supervision to be consistent. SPECTRA therefore takes moving objects from the raw LiDAR sweep nearest each image, inserts them into the dense depth maps and marks them in a dedicated \texttt{moving} layer, so that the labels cover both the static and the moving parts of the scene.

The densification pipeline was designed for labels that are accurate, usable for learning and faithful to scene dynamics, which no single sensor provides on its own. LiDAR alone gives metrically accurate but sparse supervision and, after mapping, often lacks independently moving objects. Depth inferred from RGB alone is dense but less accurate, with edges softened by the regularization of convolutional networks.

SPECTRA therefore releases its dense depth maps together with the measured LiDAR points and a per-pixel support map, and leaves it to the users to decide how much of the fill to trust for training and for evaluation. This follows an established practice on DSEC~\citep{Gehrig2021}, where dense depth labels have been used to improve the training of convolutional networks\endnote{\url{https://github.com/mickeykang16/TemporalEventStereo/tree/master/pre-processing}}~\citep{cho2024temporal,chen2024event}.

The dataset also has limitations. The release is 24.8\,min long, recorded around one city, with one night sequence and two tunnel sequences, so results for these conditions rest on few sequences. The OS1-32 has 32 channels, so thin structures (poles, bicycle wheels) are sparsely measured. Dense labels come from an accumulated map, and a small alignment error between the map and the image remains possible, mostly at depth edges, where one pixel sees two surfaces. The support layer and an edge band computed from \texttt{dense} let users exclude these pixels. Finally, the sensors share a GPS-aligned trigger, but in 2025 the two images of an RGB pair are exposed 3.6 to 22\,ms apart (Section~\ref{sec:qa}).

\section{Conclusion and future work} \label{conclusion}

This paper introduced SPECTRA, a driving dataset for depth estimation with stereo event cameras. It also records a stereo RGB pair, a LiDAR and an RTK-aided GNSS/INS, and the event cameras record a GPS-aligned 20\,Hz hardware trigger. We described the acquisition platform, its calibration, provided with every sequence, and the organization of the release. We also detailed the pipeline that turns LiDAR measurements into dense depth labels with a segmentation-guided fill, released together with the measured points, a support map, a moving-object layer and the stereo disparity.
The 26 sequences (24.8\,min, 10.2\,km) cover day, dawn, night, tunnels and different traffic conditions, with geo-referenced poses and depth labels for both model-based and learning-based methods. The labels agree with the raw LiDAR scan on 91\,\% of the pixels, the trajectory stays within 0.13\,m of the withheld INS, and fine-tuning a stereo event network on SPECTRA reduces its disparity error by~33\,\% on test sequences not used for training.
The baselines give reference results per condition, including night, dawn and tunnels, for monocular depth, LiDAR odometry and stereo event depth. Beyond stereo event depth, the data can serve visual and LiDAR odometry, moving-object segmentation and cross-modal fusion.

Semantic segmentation and object detection labels are in preparation and will be added in a future release, together with an official train/validation/test split and further sequences. A car-mounted platform with shockproof, water-resistant sensor mounts is being built to record in rain, fog and snow, which SPECTRA does not cover yet.

\section*{Acknowledgment}
The authors would like to thank Arnaud Citerin for setting up the hosting of the dataset.
This work was supported by the French National Research Agency (ANR) through the CERBERE project (\url{https://doi.org/10.67599/ANR-21-CE22-0006}).

\section*{Data availability}
SPECTRA is publicly available at \url{https://litis-spectra.univ-rouen.fr/}. The release (367.3\,GB) is split into one archive per sequence and data type (calibration, RGB, events, LiDAR map and trajectory, raw LiDAR scans, depth, previews, raw ROS bag), so that users download only what they need. Sizes and SHA-256 checksums of all archives are listed in \texttt{FILES.json}, and of all unpacked files in \texttt{SHA256SUMS}. The toolkit and documentation are available at \url{https://github.com/jiheddachraoui/SPECTRA}. The data are released under the Creative Commons Attribution-NonCommercial-ShareAlike 4.0 International license (CC BY-NC-SA 4.0), and the toolkit under the BSD 3-Clause license.

\theendnotes

\bibliographystyle{SageH}
\bibliography{references}

\end{document}